\documentclass[letterpaper]{article}
\usepackage{aaai2027}
\usepackage[hyphens]{url}
\usepackage{graphicx}
\usepackage{natbib}
\usepackage{caption}
\usepackage{booktabs}
\usepackage{amsmath}
\usepackage{amssymb}
\usepackage{bm}
\usepackage{makecell}
\usepackage{pifont}

\newcommand{\cmark}{\ding{51}}
\newcommand{\xmark}{\ding{55}}

\title{Beyond the Beat: Integrating Lyrics and Music for Emotion and Semantic Aware Dance Generation}
\author{
    Xinhao Cai\textsuperscript{\rm 1},
    Minghang Zheng\textsuperscript{\rm 1},
    Xin Jin\textsuperscript{\rm 2},
    Song-Chun Zhu\textsuperscript{\rm 2,3,4},
    Yang Liu\textsuperscript{\rm 1,4}\corresponding
}
\affiliations{
    \textsuperscript{\rm 1}Wangxuan Institute of Computer Technology, Peking University\\
    \textsuperscript{\rm 2}Beijing Institute for General Artificial Intelligence\\
    \textsuperscript{\rm 3}School of Intelligence Science and Technology, Peking University\\
    \textsuperscript{\rm 4}State Key Laboratory of General Artificial Intelligence, Peking University\\
    xinhao.cai@stu.pku.edu.cn, \{minghang, yangliu\}@pku.edu.cn, jinxinbesti@foxmail.com
}

\begin{document}

\maketitle

\begin{abstract}
Dance generation is a challenging yet important task, as generating dance sequences that align with music and lyrics can alleviate the complexity and difficulty of choreography. However, existing methods only consider music as a control condition, neglecting the content of the lyrics---an essential element in real-world choreography, as \textit{motif} in dance movements often reflect the semantical and emotional resonance of the lyrics. In this work, we collect the first tri-modal dataset with music, lyrics, and dance motions, along with emotional and semantic annotations. We also propose the first dance generation framework that simultaneously considers the emotional and semantic resonance in music, lyrics, and dance, addressing two core challenges: (1) the abstract nature of lyrics, which lack direct correspondence to specific dance poses; and (2) the temporally sparse alignment between lyrics and dance, where lyrics primarily shape \textit{motif} frames rather than the entire sequence. To tackle these challenges, we first identify motif keyframes by detecting peaks of resonance between lyrics, music, and dance, where the emotional/semantic dimensions achieve maximum alignment. These motif keyframes that reflect the highlights of the lyrics are generated first. They then guide a music-based diffusion model to synthesize a complete sequence synchronized with rhythm and beat. Both qualitative and quantitative experiments demonstrate that our method can synthesize dance sequences that conform to both lyric and music conditions.
\end{abstract}

\begin{links}
    \link{Code}{https://github.com/oceanflowlab/BeyondTheBeat}
\end{links}

\section{Introduction}
\label{sec:intro}

Dance is a unique art form with diverse styles and complex features, widely appearing in various video platforms and performances. Joint dynamics help identify dance steps~\cite{yang2025dtignet}, and formation changes help assess group coordination~\cite{du2026formation}. Choreographers must also time gestures to both music and lyrics.

\begin{figure}[t]
\centering
\begin{tabular}{@{}c@{}}
\includegraphics[width=0.33\columnwidth]{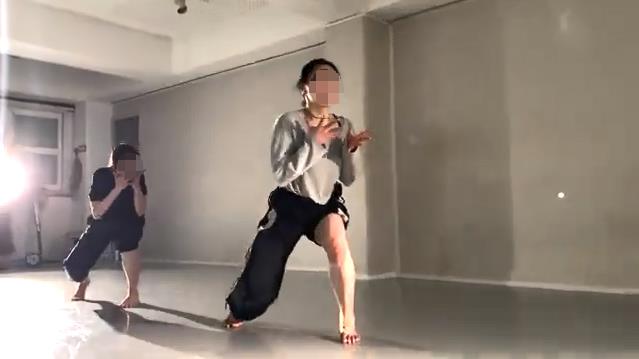}%
\includegraphics[width=0.33\columnwidth]{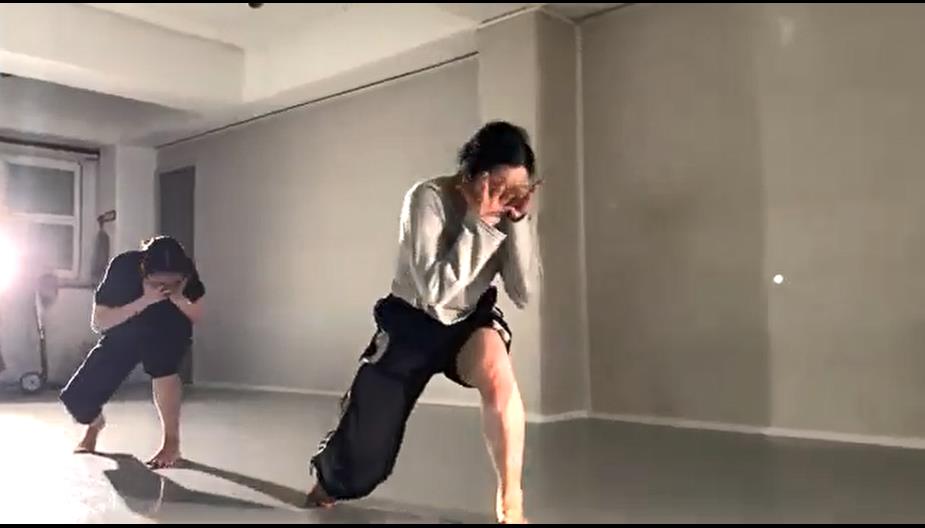}%
\includegraphics[width=0.33\columnwidth]{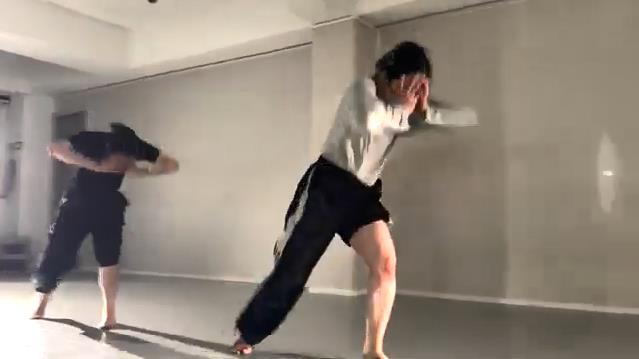} \\
(a) Lyric: Don't \textbf{cry}, snowman \quad Emotion: \textbf{sadness} \\
\includegraphics[width=0.33\columnwidth]{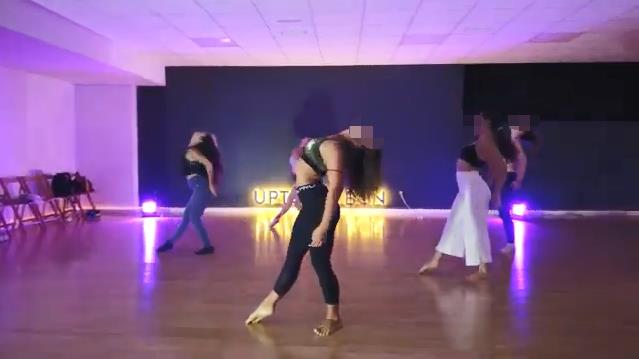}%
\includegraphics[width=0.33\columnwidth]{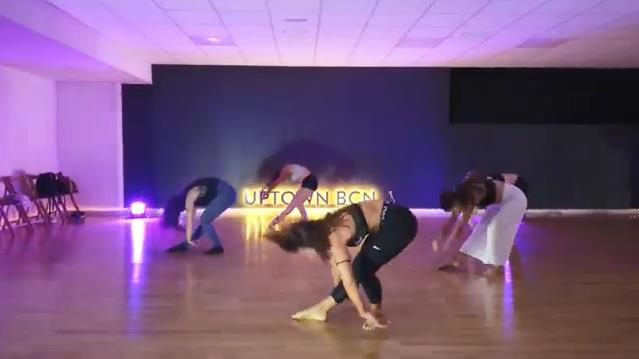}%
\includegraphics[width=0.33\columnwidth]{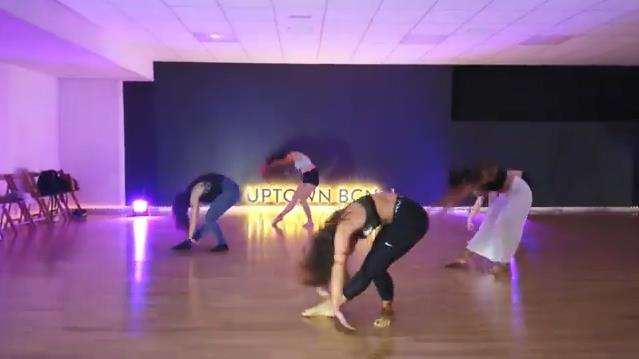} \\
(b) Lyric: I'm \textbf{falling} \quad Emotion: \textbf{fear}
\end{tabular}
\caption{\label{fig1}The dance should correspond to the lyrics both semantically and emotionally, reflecting salient imagery embedded within song lyrics and aligning coherently with the emotional dimensions of the accompanying lyrics.}
\end{figure}

Existing works~\cite{aist,bailando,edge} have explored the generation of dance sequences based on pure music and have achieved notable accomplishments.
However, these methods primarily focus on music control while neglecting the semantic and emotional connections between many dances and their lyrics. Choreographers usually align motions with lyrical semantics (e.g., gestures for ``cry'' in Fig.~\ref{fig1} (a)) and emotional rhythm (e.g., falling pose for fearful lyrics in Fig.~\ref{fig1} (b)).

In music--choreography correspondence, melody primarily conveys affective atmosphere, whereas lyrics provide explicit semantic intent. 1)~Listeners remember sung melodies better than instrumental ones~\cite{vocal1}. In dance, particular words can also coincide with distinctive gestures, such as a heart shape for ``love''~\cite{A}. 2)~Melodic features are often polysemic: a slow passage may indicate calmness or sorrow. However, as shown in Fig.~\ref{fig1}, explicit lyrics such as ``cry'' or ``I am falling'' constrain interpretation toward concrete embodied meanings. Generating choreography solely from acoustic features may therefore produce rhythmic alignment but semantic mismatch---for example, expansive gestures during lyrics about isolation or upward dynamics when the lyric describes falling.

Therefore, in this work, we study how to integrate lyrics and music for emotion and semantic-aware dance generation. However, three critical barriers hinder lyric-aware dance generation: \textit{(1)~the absence of lyric-annotated dance datasets for model training and evaluation.} Most of the existing dance generation datasets~\cite{aist,melody} are based on pure music, lacking lyric modality and emotional and semantic annotation. \textit{(2)~The abstract nature of lyrical content.} Unlike action-descriptive texts, lyrics primarily influence atmospheric and emotional qualities rather than directly specifying particular body poses. This makes it more difficult for the model to learn the alignment of the lyrics to the dance. \textit{(3)~The temporal sparsity of lyrical influence.} The impact of lyrics on dance sequences shows a significant difference between ordinary passages and climactic components called motifs, where lyrical and emotional influences predominantly guide motif poses during dramatic peaks rather than uniformly affecting the entire sequence. In essence, while lyrics anchor the emotional high points, the remaining sequence must prioritize musicality and seamless transitions to maintain the structural integrity and aesthetic variety of the dance.

To address the above challenges, we collect a tri-modal dataset with music, lyrics, and dances and propose the first framework for joint emotion and semantic-aware dance generation from both lyrics and music. \textit{Firstly, we propose an automated pipeline for scalable dataset construction.} We collect music-dance videos with a wide range of music styles from online platforms, extracting dance motion sequences via pose estimation and transcribing lyrics using speech-to-text technology, and providing the dance sequences with emotional and semantic annotations. The quality of the dataset is guaranteed by automatic and manual checks.
\textit{Secondly, we propose a two-stage generation pipeline that explicitly disentangles the challenges of lyrical abstraction and temporal sparsity of lyrical influence.} We utilize pre-trained models to analyze the emotional labels of lyrics and to obtain the semantic features of the lyrics. In image generation, ReART~\cite{tang2026reart} retrieves separate visual references for subject matter and mood. We apply a similar distinction to lyrics, encoding meaning and emotion separately to guide motif poses. To obtain the correspondence between the lyrics and dance in terms of semantics and emotions, we analyze the dance video frame by frame and match it with the semantics and emotions of the lyrics. We identify the motif poses that exhibited a high degree of emotional and semantic consistency with the lyrics and propose a motif poses generation model to generate motif poses guided by the emotions and semantics of the lyrics. Considering the temporal sparsity of lyrical influence, the first-stage model is only trained to generate motif poses. These poses then guide a second stage where a diffusion model synthesizes a complete, rhythmically coherent sequence conditioned on music beats and pre-generated motifs.

In total, our contributions are:
\begin{itemize}
    \item We propose a novel tri-modal dataset with lyric-dance-music data and provide semantical and emotional annotations, facilitating training and evaluation for lyric-aware dance generation.
    \item We propose the first framework for joint emotion and semantic-aware dance generation from both lyrics and music. We use a two-stage pipeline that first predicts lyric-aligned motif poses and then completes the sequence with music-guided diffusion, ensuring both semantic-emotional fidelity and rhythmic coherence.
    \item Both qualitative and quantitative experiments demonstrate that our method can synthesize dance sequences that conform to both lyric and music conditions.
\end{itemize}

\begin{table*}[t]
    \centering
    \small
    \setlength{\tabcolsep}{5pt}
    \begin{tabular}{lccccccc}
    \toprule
    Dataset & \makecell[c]{Motion\\Type} & Music & \makecell[c]{Textual\\Anno.} & \makecell[c]{Total\\Hours} & SMPL & \makecell[c]{Semantic\\Anno.} & \makecell[c]{Emotional\\Anno.} \\
    \midrule
    KIT~\shortcite{KIT} & Daily Actions & \xmark & Description & $10.33$ & \cmark & \xmark & \xmark \\
    HumanML3D~\shortcite{humanml3d} & Daily Actions & \xmark & Description & $28.59$ & \cmark & \xmark & \xmark \\
    GrooveNet~\shortcite{groove} & Dance & \cmark & \xmark & $0.38$ & \xmark & \xmark & \xmark \\
    Dance w/ Melody~\shortcite{melody} & Dance & \cmark & \xmark & $1.6$ & \xmark & \xmark & \xmark \\
    AIST++~\shortcite{aist} & Dance & \cmark & \xmark & $5.2$ & \cmark & \xmark & \xmark \\
    FineDance~\shortcite{finedance} & Dance & \cmark & \xmark & $7.7$ & \cmark & \xmark & \xmark \\
    \midrule
    Ours & Dance & \cmark & Lyrics & $10.02$ & \cmark & \cmark & \cmark \\
    \bottomrule
    \end{tabular}
    \caption{Comparisons of human motion or dance datasets.}\label{tab:dataset}
\end{table*}

\section{Related Works}
\label{sec:rwork}

\subsection{Human Motion Generation}
Text-to-motion methods include variational models~\cite{TEMOS}, discrete token models~\cite{t2mgpt}, and diffusion models~\cite{mdm,MD}. InteractMove~\cite{cai2025interactmove} uses text to specify how a person interacts with movable objects in a 3D scene. Lyrics often convey a mood without specifying an action. This raises the question of which aspects of motion to control. ConMo~\cite{gao2025conmo} separates subject and camera motion for selective transfer between videos. For talking portraits, PSA-NeRF~\cite{xu2025psanerf} uses spatial attention to link speech to facial regions. For dance, we ask when a lyric should guide motion. We select motif frames based on lyrical meaning and emotion.

\subsection{Music-to-Dance Generation}
Early methods learned music--motion mappings from examples~\cite{dancematch1,dancematch3} or retrieved motions by music similarity~\cite{dancematch2}.
Music-driven models~\cite{aist,bailando} generate full sequences. TM2D~\cite{tm2d} also accepts action descriptions.
EDGE~\cite{edge} uses diffusion to generate and edit dances of arbitrary length.
EDMG~\cite{edmg} focuses on long-dance generation efficiency. Lodge~\cite{lodge} first generates dance primitives, whereas AtomicDance~\cite{cai2026atomicdance} plans the type and timing of movements from music. DanceBA~\cite{danceba} models rhythm, and Beat-It~\cite{beatit} aligns key poses with beats. We use lyrics to guide poses and beats to guide transitions.
In this work, we propose the first framework that uses both lyrics and music signals to control the dance generation.

\subsection{Motion/Dance Datasets}
The acquisition of human motion datasets remains crucial yet challenging in this domain.
Foundational datasets such as Human3.6M~\cite{human36m} and BABEL~\cite{BABEL} primarily captured daily human activities categorized by action types. Datasets like KIT~\cite{KIT} and HumanML3D~\cite{humanml3d} provide extensive human motion sequences paired with textual descriptions. However, their textual annotations are concrete, different from abstract lyrics.
Therefore, these motion datasets are ill-suited for dance generation due to the substantial discrepancy between quotidian movements and choreographic expressions.
While GrooveNet~\cite{groove} collected music-dance pairs through motion capture systems, its scope is restricted to electronic dance music with limited duration. The Dance with Melody dataset~\cite{melody}, AIST++~\cite{aist}, and FineDance~\cite{finedance} expanded dance genre coverage. These datasets do not explicitly annotate how individual lyric phrases relate to dance poses.

\begin{figure}[t]
\centering
\includegraphics[width=0.83\columnwidth]{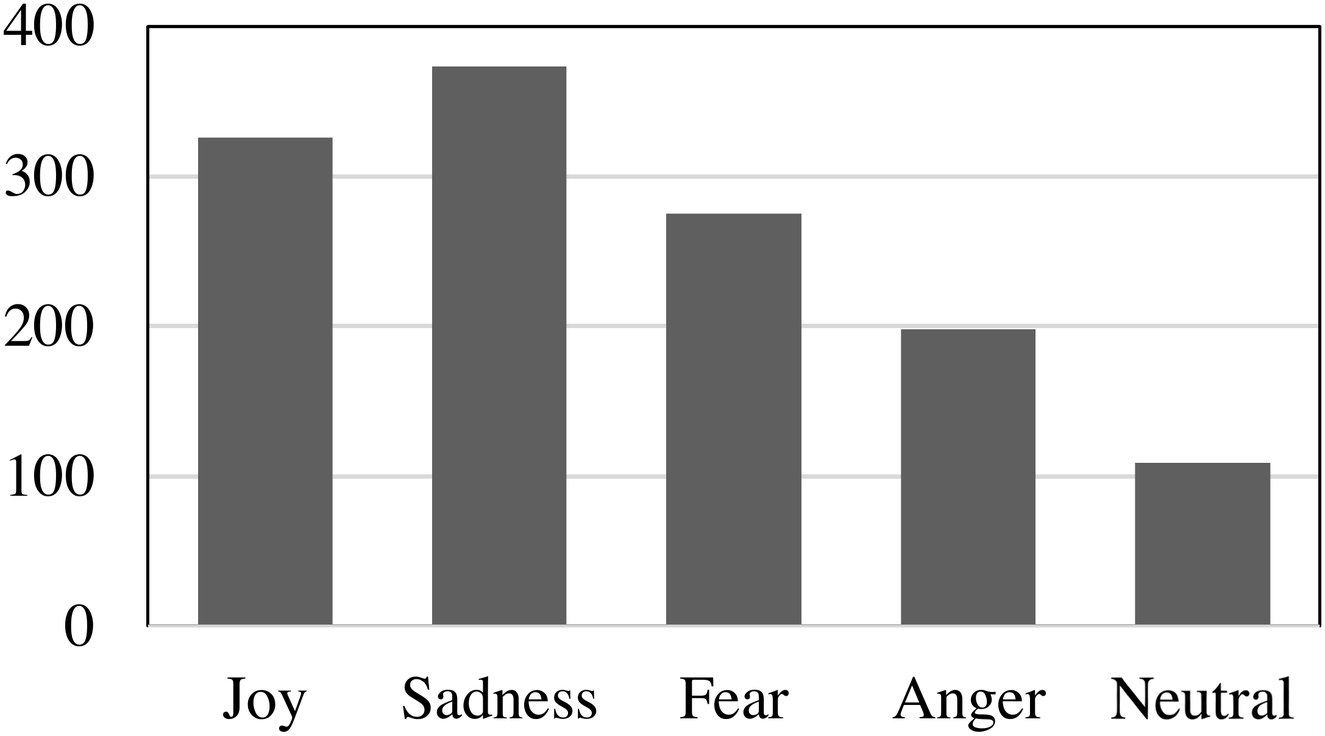}
\caption{\label{fig:stat}The distribution of emotional annotations in our dataset.}
\end{figure}

\section{Method}

\begin{figure*}[t]
\centering
\includegraphics[width=\textwidth]{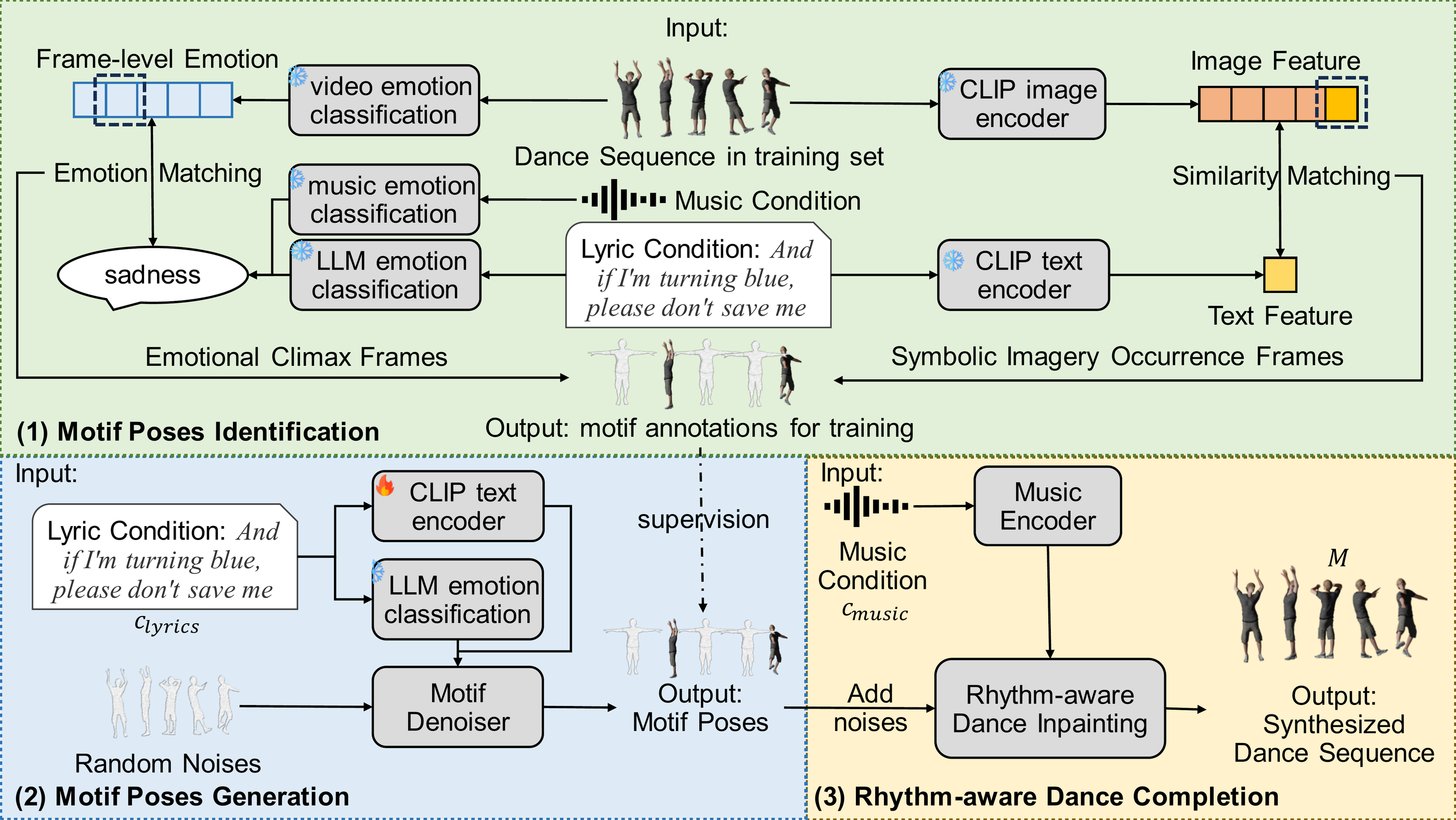}
\caption{\label{fig2}The overall framework. We first identify the \textit{motif} frames in the training samples. In the first stage, the model generates human poses for motif frames by analyzing semantic and emotional features. Subsequently, the second stage performs rhythm-aware motion completion.}
\end{figure*}

\subsection{Problem Formulation and Overview}
From music condition $c_{\text{music}}$ and lyric condition $c_{\text{lyric}}$, our goal is to generate a dance sequence $M = (m_1, m_2, \dots, m_N)$ with the frame number $N$ equal to the music length times the frame-rate.
We construct a tri-modal music-dance-lyric dataset for this problem. As shown in Fig.~\ref{fig2}, we first decide which frames are the motif frames, then generate human poses corresponding to motif frames in dance motions, which are particularly those temporal segments exhibiting emotional climaxes or semantically rich motion semantics. Subsequently, we apply a rhythm-aware dance completion model to derive the complete dance sequence.

\subsection{Tri-modal Dataset Construction}
\label{sec:dataset}
\textbf{Data collection.} We annotated a trimodal dataset comprising synchronized lyrics, music, and dance sequences, ultimately compiling 10.02 hours of choreographically annotated dance data that is coordinated with music and lyrics. Our dataset comprises diverse dance genres collected from online video platforms, including street dance, jazz, K-pop, and children's songs. Human pose estimation is conducted using the PyMAF-X~\cite{pymafx} framework to convert the dance videos into motion sequences. Given the absence of existing lyric annotations, we employed speech recognition technology~\cite{whisper} to extract and temporally align lyrical content with corresponding video segments. Following annotation, we segmented songs and dances at the sentence level to create shorter clips, enabling both fine-grained emotional labeling and efficient model training. Finally, we obtain a tri-modal dataset with temporally aligned music, lyrics, and dance motions. For cleaning, during motion reconstruction, we filter out low-quality skeletons based on reconstruction confidence.

\textbf{Emotional annotation.}
To accurately identify and classify emotional characteristics in dance sequences and align them with the emotional expressions conveyed in lyrics, we adopt the EMOTIC framework~\cite{emotic} and reorganize its 26 categories into five dance-related emotions: sadness, joy, fear, anger, and neutral. This enhances classification accuracy and reduces annotation sparsity, while still capturing the core emotional states commonly expressed through choreographic movement. Lyrical emotion analysis is performed using the Gemini~\cite{gemini} model, which is asked to classify the emotion type for each lyric sentence.
For cleaning of the motif annotation, pairs with low semantic and emotional response scores are discarded to ensure high alignment quality. A user study (Tab.~\ref{tab:user}) further assesses the quality of our dataset and the reliability of emotional annotations.

\textbf{Comparisons with existing datasets.} We show comparisons with other motion or dance datasets in Tab.~\ref{tab:dataset} and the distribution of our emotional annotations in Fig.~\ref{fig:stat}. Ours is the first dataset to align dance, music, and lyrics together. Our dataset demonstrates diversity in musical genres and dance styles while maintaining alignment between lyrical content and choreographic movements. Our dataset encompasses a wide variety of dance-lyric relationships. This includes children's songs and folk ballads, where movements often provide a direct literal embodiment of the lyrics (e.g., flapping or running), as well as adult-oriented music that explore more abstract metaphorical expressions and sophisticated emotional layers.

\subsection{Emotion-and-Semantic-Aware Dance Generation}

In dance choreography and performance, significant attention is devoted to climactic segments where narrative progression and emotional intensity reach their peaks.
Similarly, the influence of musical and lyrical elements on dance exhibits temporal sparsity, with particular moments (\textit{motifs}) demonstrating higher mutual responsiveness and synchronization between music, lyrics, and kinesthetic expressions.
Current dance generation approaches, which typically employ primitive dance databases for motion matching/retrieval, synthesize complete sequences directly from musical features, or partition lengthy performances into fixed-duration segments, fail to address these critical climactic components explicitly. To address this limitation, we propose a two-stage framework where the initial phase prioritizes the generation of motif poses for these climactic segments based on lyrical conditions, followed by a subsequent motion completion stage. This paradigm shift enables the focused modeling of dance semantics at emotional peaks while maintaining temporal coherence with musical structures.

\subsubsection{Baseline Revisit}
We first revisit the baseline diffusion model we use as the sampling method for dance generation. Diffusion models involve a forward process $q$ that perturbs data $x$ into Gaussian noise and a reverse process $f_\theta$ that recovers it. The forward transition is simplified as: $q(x_t \mid x) = \mathcal{N}(\sqrt{\alpha_t}x, (1 - \alpha_t)\mathbf{I})$, where $\alpha_t$ is a monotonically decreasing schedule ensuring convergence to $\mathcal{N}(0, \mathbf{I})$. For the denoising phase, we employ a network $f_\theta(x_t, t, c)$ to directly reconstruct the original signal $x$ conditioned on $c$, rather than predicting the added noise. We leverage the MSE loss $\mathcal{L}_{0}$ to optimize the network. To enhance the physical plausibility of synthesized dance sequences, we incorporate auxiliary loss functions into the optimization framework to explicitly regularize biomechanical constraints and dynamic coherence. We add losses encouraging the generated dance to match the ground truth in the aspects of joint positions loss $\mathcal{L}_{\text{pos}}=\frac{1}{N}\sum_{i=1}^{N}[\Vert x_0^{(i)}-\hat{x}_0^{(i)} \Vert_2^2]$, joint velocities loss $\mathcal{L}_{\text{vel}}=\frac{1}{N-1}\sum_{i=1}^{N-1}[\Vert (x_0^{(i+1)}-x_0^{(i)})-(\hat{x}_0^{(i+1)}-\hat{x}_0^{(i)}) \Vert_2^2]$, and foot contact consistency loss $\mathcal{L}_{f}=\frac{1}{N-1}\sum_{i=1}^{N-1}[\Vert \hat{x}_0^{(i+1)}-\hat{x}_0^{(i)}\times f_{c}^{(i)} \Vert_2^2]$. Here, $x_0^{(i)}$ denotes the $i$-th frame of the dance sequence, and $f_c^{(i)}$ is a binary mask indicating whether contact occurs in the $i$-th frame.

\subsubsection{Motif Poses Identification}
\label{sec:key}
Choreographic sequences often contain distinctive poses, termed motifs, that play critical roles in emotional expression and narrative communication. We therefore identify motif frames from two complementary perspectives: lyrical semantic relevance and emotional consistency. Specifically, the semantic branch selects frames that visually correspond to the symbolic or narrative content of the lyrics, while the emotional branch identifies frames whose visual emotions are consistent with the emotional cues conveyed by either the music or the lyrics. These selected motif frames are treated as the frames requiring focused optimization in the first stage.

For semantic motif identification, we compute the semantic relevance between each frame and the corresponding lyric using a pre-trained CLIP model. Let $f_{\text{text}}$ denote the CLIP-encoded lyric feature, and $f_{\text{img}_i}$ the CLIP-encoded feature of the $i$-th video frame. The semantic motif frame index is computed as:
$\mathcal{I}_{\text{sem}} = \arg\max_{i=1,\dots,N} \operatorname{sim}(f_{\text{text}}, f_{\text{img}_i}),$
where $\operatorname{sim}(\cdot, \cdot)$ denotes cosine similarity. This identifies the frame that best visually matches the symbolic or narrative imagery expressed in the lyrics.

For emotional motif identification, we use the emotion annotations constructed previously for the dance sequences, music, and lyrics. Specifically, the visual emotion of the $i$-th dance frame is denoted as $\text{cls}_{\text{img}_i}$ and is obtained using a pre-trained video emotion classification model. The music emotion $\text{cls}_{\text{music}}$ is predicted using a pre-trained music emotion recognition model, while the lyrical emotion $\text{cls}_{\text{lyrics}}$ is obtained through LLM-based sentiment analysis. Since emotional peaks in dance may be triggered by either the sonic atmosphere of the music or the semantic resonance of the lyrics, a frame is selected as an emotional motif when its visual emotion matches either source:
$\mathcal{I}_{\text{emo}} = \{i \mid \text{cls}_{\text{img}_i}=\text{cls}_{\text{music}}\text{ or }\text{cls}_{\text{img}_i}=\text{cls}_{\text{lyrics}}\}.$

The final motif frame set $\mathcal{I}_{\text{motif}}$ is obtained by taking the union of the semantically and emotionally critical frames:
$\mathcal{I}_{\text{motif}} = \mathcal{I}_{\text{sem}} \cup \mathcal{I}_{\text{emo}}.$
This union allows the identified motifs to cover both lyric-related semantic highlights and emotionally salient moments. User studies in Tab.~\ref{tab:user} further confirm the semantic and emotional consistency of the selected motif frames.

\begin{table*}[t]
    \centering
    \small
    \setlength{\tabcolsep}{1.6pt}
    \begin{tabular}{l|ccccc|cccccc}
    \toprule
        & \multicolumn{5}{c|}{Conditional Consistency Metrics} & \multicolumn{6}{c}{Dance Quality Metrics}\\
        Method & R@1$\uparrow$ & R@2$\uparrow$ & R@3$\uparrow$ & \makecell[c]{MM\\Dist$\downarrow$} & \makecell[c]{Emo\\Acc$\uparrow$} & $Dist_k$$\rightarrow$ & $Dist_g$$\rightarrow$ & BAS$\uparrow$ & \makecell[c]{Vel.\\Jump$\rightarrow$} & AngVar$\rightarrow$ & PFC$\downarrow$\\
    \midrule
        Ground Truth & $42.5^{\pm.6}$ & $52.7^{\pm.7}$ & $65.4^{\pm.7}$ & $4.50^{\pm.01}$ & $64.0^{\pm1.9}$ & $10.90^{\pm.15}$ & $6.81^{\pm.09}$ & $0.26^{\pm.01}$ & $0.17^{\pm.02}$ & $0.370^{\pm.013}$ & $1.42^{\pm.02}$ \\
    \midrule
        EDGE~\shortcite{edge} & $12.6^{\pm.5}$ & $18.0^{\pm.7}$ & $27.6^{\pm.9}$ & $15.41^{\pm.15}$ & $29.3^{\pm1.1}$ & $\bm{11.05^{\pm.09}}$ & $6.98^{\pm.08}$ & $\bm{0.26^{\pm.02}}$ & $0.21^{\pm.3}$ & $0.440^{\pm.009}$ & $1.67^{\pm.04}$ \\
        Bailando~\shortcite{bailando} & $10.8^{\pm.6}$ & $16.1^{\pm.8}$ & $23.7^{\pm.8}$ & $16.98^{\pm.19}$ & $24.4^{\pm.8}$ & $12.13^{\pm.12}$ & $7.09^{\pm.09}$ & $0.22^{\pm.01}$ & $0.25^{\pm.01}$ & $0.424^{\pm.024}$ & $1.64^{\pm.03}$ \\
        TM2D~\shortcite{tm2d} & $16.3^{\pm.4}$ & $23.9^{\pm.5}$ & $31.7^{\pm.4}$ & $9.64^{\pm.13}$ & $22.7^{\pm.8}$ & $10.44^{\pm.08}$ & $7.04^{\pm.05}$ & $0.23^{\pm.02}$ & $0.25^{\pm.02}$ & $0.479^{\pm.028}$ & $1.69^{\pm.04}$ \\
        Lodge~\shortcite{lodge} & $13.0^{\pm.3}$ & $20.7^{\pm.4}$ & $28.5^{\pm.4}$ & $9.93^{\pm.11}$ & $26.6^{\pm.5}$ & $10.59^{\pm.11}$ & $7.21^{\pm.06}$ & $0.25^{\pm.01}$ & $0.22^{\pm.01}$ & $0.488^{\pm.021}$ & $1.65^{\pm.03}$ \\
        BADM~\shortcite{badm} & $15.1^{\pm.2}$ & $21.2^{\pm.2}$ & $29.5^{\pm.3}$ & $9.77^{\pm.11}$ & $25.4^{\pm.8}$ & $10.15^{\pm.09}$ & $7.03^{\pm.04}$ & $0.24^{\pm.01}$ & $0.26^{\pm.03}$ & $0.451^{\pm.015}$ & $1.62^{\pm.03}$ \\
        Ours & $\bm{21.7^{\pm.2}}$ & $\bm{27.2^{\pm.5}}$ & $\bm{35.3^{\pm.6}}$ & $\bm{8.05^{\pm.07}}$ & $\bm{35.4^{\pm.3}}$ & $10.73^{\pm.09}$ & $\bm{6.95^{\pm.06}}$ & $\bm{0.26^{\pm.01}}$ & $\bm{0.15^{\pm.01}}$ & $\bm{0.327^{\pm.015}}$ & $\bm{1.59^{\pm.05}}$ \\
    \bottomrule
    \end{tabular}
    \caption{Quantitative results. An up-arrow $\uparrow$ indicates the performance is better if the value is higher. We use \textbf{bold} to represent the best result in the table. $\pm$ indicates 95\% confidence interval.}\label{tab:exp1}
\end{table*}

\subsubsection{Motif Poses Generation}
\label{sec:stage1}
To address the temporal sparsity of lyrical influence, where only a few frames strongly reflect semantic or emotional content, we first generate only the motif poses identified in $\mathcal{I}_{\text{motif}}$. Given a lyric condition $c_{\text{lyric}}$, we employ an emotion encoder $\text{Enc}_{\text{emo}}$ and a semantic encoder $\text{Enc}_{\text{sem}}$ to obtain the emotion feature and the semantic feature. These are combined into a unified condition $c$. To encourage the model to focus only on these sparse motif poses, we introduce a special T-pose $\mathbf{m}_{\text{T}}$, a fixed placeholder pose that represents ``non-motif'' frames. During training, for each sample, we replace all non-motif frames $i \notin \mathcal{I}_{\text{motif}}$ with $\mathbf{m}_{\text{T}}$, and only retain ground-truth poses for $i \in \mathcal{I}_{\text{motif}}$. This sparse supervision enables the model to learn to focus on the motif pose generation. Formally, the training input is a noisy motion sequence $x_t$ (with T-poses at non-motif positions) and the conditioning $c$. The motif denoising model learns to reconstruct the target sequence:
$\hat{M} = \text{Model}(x_t, c),$
where $\hat{M} = (\hat{m}_1, \dots, \hat{m}_N)$ includes both generated motif poses $\hat{m}_i$ for $i \in \mathcal{I}_{\text{motif}}$ and preserved $\mathbf{m}_{\text{T}}$ for other frames.

\begin{table}[t]
    \centering
    \small
    \setlength{\tabcolsep}{3pt}
    \begin{tabular}{cccc|ccc}
    \toprule
        \makecell[c]{Motif\\Guid.} & \makecell[c]{Sem.\\Guid.} & \makecell[c]{Lyric\\Emo.} & \makecell[c]{Music\\Emo.} & \makecell[c]{R@1\\$\uparrow$} & \makecell[c]{Emo\\Acc$\uparrow$} & \makecell[c]{IoU\\$\uparrow$} \\
    \midrule
        \xmark & \cmark & \cmark & \cmark & $17.3$ & $29.9$ & $-$ \\
        \cmark & \cmark & \xmark & \xmark & $21.2$ & $30.2$ & $47.9\%$ \\
        \cmark & \xmark & \cmark & \xmark & $19.2$ & $35.7$ & $35.4\%$ \\
        \cmark & \xmark & \cmark & \cmark & $19.5$ & $\bm{36.1}$ & $44.5\%$ \\
        \cmark & \cmark & \cmark & \xmark & $20.3$ & $34.2$ & $58.7\%$ \\
        \cmark & \cmark & \cmark & \cmark & $\bm{21.7}$ & $35.4$ & $\bm{66.1\%}$ \\
    \bottomrule
    \end{tabular}
    \caption{Ablation studies on each module we use.}\label{tab:exp3}
\end{table}

\subsubsection{Rhythm-Aware Dance Completion}
\label{sec:stage2}
Dance sequences must not only semantically and emotionally reflect the lyrical content but also align structurally with the rhythm and beat of the accompanying music. To this end, our second-stage generation module performs rhythm-aware motion inpainting that fills in the non-motif segments, originally represented as placeholder T-poses, with plausible, beat-aligned dance motions. We use Jukebox as the music encoder to extract temporal rhythm features from the music track. The input to this stage is the partially completed motion sequence $\hat{M} = (\hat{m}_1, \dots, \hat{m}_N)$, which contains accurate motif poses and placeholder T-poses (denoted $\mathbf{m}_{\text{T}}$). The goal of this stage is to replace all T-poses with valid motion while preserving the previously generated motif poses unchanged. To achieve this, we introduce a noise-masking mechanism that selectively adds Gaussian noise only to the T-pose positions during the forward diffusion process. Specifically, we define a binary mask vector $\mathbf{k} \in \{0,1\}^N$, where $k_i = 1$ if $\hat{m}_i$ is a motif pose and $k_i = 0$ if $\hat{m}_i = \mathbf{m}_{\text{T}}$. The noisy input at timestep $t$ is then computed as:
$\hat{M}_t' = \hat{M} \odot \mathbf{k} + \mathbf{n} \odot (1 - \mathbf{k}),$
where $\odot$ denotes the Hadamard product and $\mathbf{n}$ is a sampled Gaussian noise. During the reverse diffusion process, a DDPM model conditioned on both the lyric and music features gradually denoises the T-pose positions, generating temporally coherent and musically synchronized motion:
$M_{\text{out}} = \text{Model}(\hat{M}_t', c),$
where $c$ includes both lyric-based semantic/emotional encodings and music-based rhythm features.
This selective inpainting strategy enables the model to generate smooth transitions and rhythmically consistent motions for non-motif regions, while ensuring that the choreographically significant motif poses, already optimized in the first stage, are preserved intact in the final output.

\section{Experiments}
\label{sec:exp}

\subsection{Metrics}

\begin{table*}[t]
    \centering
    \small
    \setlength{\tabcolsep}{5pt}
    \begin{tabular}{clccccc}
    \toprule
        Index & Method & \makecell[c]{Choreographed\\by a human?} & \makecell[c]{Fit in\\the music?} & \makecell[c]{Smooth and\\natural?} & \makecell[c]{Related to\\lyrical meaning?} & \makecell[c]{Related to\\lyrical emotion?} \\
    \midrule
        1 & Ground Truth & $3.52$ & $3.76$ & $4.05$ & $3.33$ & $3.81$ \\
        2 & Semantical and Emotional Annotation & N/A & N/A & N/A & $3.76$ & $4.05$ \\
    \midrule
        3 & EDGE~\cite{edge} & $1.91$ & $3.00$ & $3.53$ & $2.81$ & $2.86$ \\
        4 & TM2D~\cite{tm2d} & $1.24$ & $3.05$ & $3.29$ & $\bm{3.19}$ & $3.14$ \\
        5 & Ours & $\bm{2.54}$ & $\bm{3.43}$ & $\bm{3.67}$ & $3.10$ & $\bm{3.48}$ \\
    \bottomrule
    \end{tabular}
    \caption{Results of the user study. We report the mean scores on a 5-point scale. \textbf{Bold} represents the best result in the table.}\label{tab:user}
\end{table*}

To evaluate dance quality, we follow previous works~\cite{aist,bailando,edge} and adopt: (1)~$Dist_k$ and $Dist_g$, which measure the distributional spread of generated dances in kinetic and geometric feature spaces, respectively; (2)~Beat Alignment Score (BAS), which evaluates music--dance synchronization; and (3)~Physical Foot Contact score (PFC), which measures foot-contact plausibility. We further introduce (4)~Velocity Jump Ratio (Velocity Jump), defined as the proportion of frames containing abrupt joint-velocity changes, and (5)~Angular Speed Variance (AngVar), computed over motion segments involving body rotations. For Velocity Jump and AngVar, values closer to those of the ground truth indicate more realistic motion dynamics. Since these metrics do not explicitly evaluate lyrical consistency, we additionally employ: (6)~Multimodal Distance (MM Dist), which measures the feature distance between a dance sequence and its lyric condition; (7)~R-precision, which ranks candidate lyrics according to MM Dist and reports the top-$k$ retrieval accuracy; and (8)~Emotional Accuracy (Emo Acc), which measures the agreement between the predicted emotion of a generated dance and its ground-truth emotion label.

\begin{figure*}[t]
\centering
\includegraphics[width=0.95\textwidth]{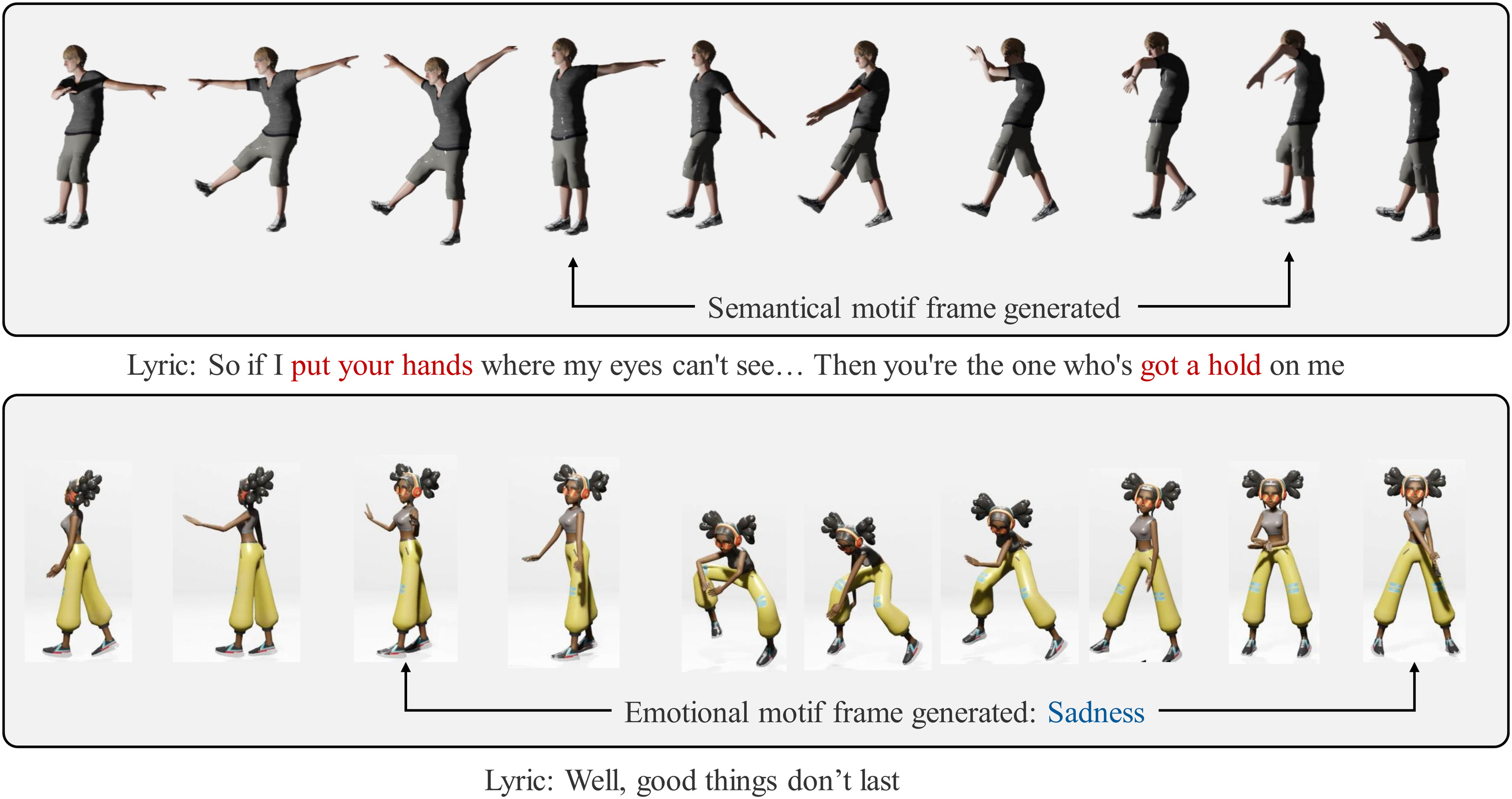}
\caption{\label{fig3}Qualitative visualization of our method. We show the motif frame generated based on lyrical semantic guidance and the full dance sequence completed subsequently.}
\end{figure*}

\subsection{Quantitative Comparisons}

\begin{table}[t]
    \centering
    \small
    \setlength{\tabcolsep}{5pt}
    \begin{tabular}{lccc}
        \toprule
        \textbf{Lyric Condition} &
        \textbf{R@1} $\uparrow$ &
        \textbf{Emo Acc.} $\uparrow$ &
        \textbf{BAS} $\uparrow$ \\
        \midrule
        Original                 & \textbf{21.7} & \textbf{35.4} & \textbf{0.26} \\
        Random Replacement       & 5.9           & 16.4          & 0.21          \\
        Motif-Lyric Replacement  & 9.8           & 19.9          & 0.22          \\
        \bottomrule
    \end{tabular}
    \caption{Effect of perturbing the lyric condition.}
    \label{tab:lyric}
\end{table}

1)~As shown in the left half of Tab.~\ref{tab:exp1}, our method achieves the best conditional-consistency performance across R-precision, MM Dist, and Emo Acc. Compared with music-only methods such as EDGE~\cite{edge} and Bailando~\cite{bailando}, the substantial improvements in R-precision and MM Dist demonstrate stronger alignment between generated dances and lyrical semantics. Our method also outperforms TM2D~\cite{tm2d}, indicating that explicitly modeling the semantic and emotional dimensions of abstract lyrics facilitates more effective lyric--dance correspondence. 2)~The right half of Tab.~\ref{tab:exp1} evaluates overall dance quality. Our method obtains $Dist_k$ and $Dist_g$ values close to the ground truth and achieves a competitive BAS, demonstrating that lyric-aware generation preserves motion diversity and music synchronization. It also produces Velocity Jump and AngVar values closest to the ground truth and achieves the best PFC among the compared methods, indicating improved motion continuity and foot-contact plausibility. Overall, our method enhances lyrical consistency without compromising dance quality or rhythmic alignment.

\subsection{Ablation Studies and Analysis}
\textbf{Component Ablation.} We evaluate the effects of motif guidance and its semantic and emotional conditions by considering four variants: replacing the input lyrics, removing the first-stage motif generation, using only semantic guidance, and using either lyrical or musical emotion guidance. The results are reported in Tab.~\ref{tab:exp3}.
Removing motif guidance degrades both R-precision and Emo Acc., showing that directly generating the complete sequence is less effective at capturing the sparse semantic and emotional highlights of lyrics. This result supports our two-stage design, which explicitly models lyric-responsive motif poses before completing the remaining dance sequence.
Semantic and emotional guidance exhibit complementary effects. Semantic guidance mainly improves R-precision but contributes less to Emo Acc., whereas emotional guidance yields the opposite trend. Combining both conditions therefore provides the strongest overall semantic and emotional consistency, confirming their distinct roles in motif generation.

\textbf{Effect of Lyric Conditions.}
We evaluate lyric utilization by replacing either the complete lyric condition or only the segments associated with motif frames. As shown in Tab.~\ref{tab:lyric}, both perturbations substantially reduce R@1, Emo Acc., and BAS. Replacing motif-associated lyrics accounts for most of the degradation, supporting our assumption that lyrical influence is concentrated around motif frames. The additional decrease caused by replacing all lyrics indicates that non-motif segments still provide useful global emotional context.

\subsection{User Study and Analysis}

Recognizing the limitations of purely quantitative metrics for evaluating dance, we conduct a user study to assess both dance quality and conditional consistency. Participants are asked to rate the following questions on a five-point scale:
\textit{(1)~Is the dance sequence choreographed by a human or a computer?
(2)~How well does the dance sequence fit the music?
(3)~Is the dance sequence smooth and natural?
(4)~To what extent is the dance sequence related to the meaning of the lyrics?
(5)~To what extent is the dance sequence related to the emotion of the lyrics?}
Twelve participants with varying levels of dance expertise are involved. All sequences are rendered under identical visual conditions and paired with the same background music. The results are reported in Tab.~\ref{tab:user}.

\textbf{Dataset quality, annotation reliability, and motif identification.}
As shown in rows~1--2 of Tab.~\ref{tab:user}, ground-truth dances exhibit strong semantic and emotional correspondence with their lyrics while maintaining high overall dance quality. The motif frames extracted from ground-truth sequences receive higher semantic and emotional scores than the complete sequences, indicating that lyric-related information is concentrated in salient frames. Since these motifs are selected according to our semantic and emotional annotations, the results support both the reliability of the annotations and the effectiveness of the motif identification strategy.

\textbf{Quality of generated dances.}
Rows~3--5 of Tab.~\ref{tab:user} show that our method outperforms the compared approaches in perceived human-likeness, music alignment, motion naturalness, and lyrical emotion, while remaining competitive in lyrical semantic consistency. These results demonstrate that our framework improves overall dance quality while preserving semantic and emotional alignment with the lyrics.
Since choreography typically expresses salient lyrical imagery rather than matching every word, we further conduct a fine-grained study in which participants identify the corresponding lyric keyword from four candidates. The identification accuracy reaches 87.5\% for ground-truth motifs, 75\% for our generated motifs, and 67\% for TM2D. This result confirms that the motifs generated by our method capture key lyrical imagery more effectively.

\subsection{Qualitative Results and Analysis}
Qualitative visualizations in Fig.~\ref{fig3} show how our model generates a dance sequence that is consistent with the lyrical condition. In the first sample, motif frames successfully reflect the key symbolic imagery: significant movement of hands (consistent with \textit{put your hands}) and gesture of dominance (consistent with \textit{got a hold}).
In the second sample, in response to the lyrical theme of sadness, the generated dance exhibits a nuanced transition from regret-filled open palms to resigned intertwined hand gestures. This visual narrative directly embodies the `helplessness' implicit in the lyrics, showcasing how the model synthesizes lyrical sentiment into a coherent and emotionally resonant performance.

\section{Conclusions}

In this work, we introduce a novel task of generating dances based on music and lyrics while keeping them semantically and emotionally consistent. We first collect a tri-modal dataset consisting of paired dance, music, and lyrics with emotional and semantical annotations. We then propose a two-stage approach that generates the motif poses first and then completes the full dance sequence. To fully utilize the information in abstract and complex lyrics, we extract the semantical and emotional features simultaneously to guide the motif poses generation. Quantitative and qualitative experiments prove its effectiveness.

\section*{Acknowledgments}
This work was supported by the
grants from the Beijing Natural Science Foundation 4252040, Beijing Nova Program and National Natural Science Foundation of China 62372014.

\bibliography{aaai2027}

\end{document}